\documentclass[11pt]{article}

\usepackage[margin=1in]{geometry}
\usepackage[T1]{fontenc}
\ifdefined\pdfminorversion\pdfminorversion=7\fi
\usepackage[expansion=false]{microtype}
\usepackage{amsmath}
\usepackage{xspace}

\IfFileExists{sourceserifpro.sty}{}{\IfFileExists{lmodern.sty}{\usepackage{lmodern}}{}}
\usepackage{scalableworlds}
\usepackage{array}
\usepackage{needspace}
\usepackage{tikz}
\usetikzlibrary{arrows.meta,calc}
\usepackage{pgfplots}
\pgfplotsset{compat=1.17}
\usepgfplotslibrary{groupplots}

\newcommand{\benchmarkname}{Solo or Spawn}
\newcommand{\bench}{\benchmarkname\xspace}

\newcommand{\modelOpus}{Claude Opus 5.5\xspace}
\newcommand{\modelHaiku}{Claude Haiku 5.5\xspace}
\newcommand{\modelSonnet}{Claude Sonnet 5.5\xspace}
\newcommand{\modelTerra}{\mbox{GPT-6.1} Terra\xspace}
\newcommand{\modelAstra}{\mbox{GPT-6} Astra\xspace}
\newcommand{\modelSol}{\mbox{GPT-6.2} Sol\xspace}
\newcommand{\modelLuna}{\mbox{GPT-6} Luna\xspace}
\newcommand{\modelFlash}{\mbox{Qwen3.8-Flash}\xspace}
\newcommand{\condA}{\textsc{Solo}\xspace}
\newcommand{\condB}{\textsc{Free}\xspace}
\newcommand{\condC}{\textsc{Asked}\xspace}
\newcommand{\condP}{\textsc{Spawn}\xspace}

\newcommand{\reportquestion}{Do Coding Agents Delegate When It Pays Off?}
\title{\benchmarkname:\\ \reportquestion}
\hypersetup{pdftitle={\benchmarkname: \reportquestion}}

\author{Xingdi Yuan}
\author{Zhengyan Shi}
\affil{Scalable Worlds\enspace\textperiodcentered\enspace
  \href{mailto:contact@scalableworlds.ai}{contact@scalableworlds.ai}}
\hypersetup{pdfauthor={Xingdi Yuan, Zhengyan Shi}}
\swresource{https://scalableworlds.ai/research/sos/}{\includegraphics{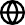}}{Blog}
\swresource{https://github.com/Scalable-Worlds/sos}{\includegraphics{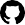}}{GitHub}
\date{Technical Report \textbullet{} December 2026}

\begin{document}

\swmaketitle[SWE Mini-Nightmares\enspace\textperiodcentered\enspace\textbf{02}]

\begingroup
\renewcommand{\thefootnote}{}
\footnotetext[0]{\scriptsize The SWE Mini-Nightmares series grew out of the little things
that get on our nerves when we’re vibe coding. We call them mini-nightmares
because each one sounds almost too small to complain about until it happens
for the third time in an afternoon. In each study, we turn one of these
recurring problems into a benchmark and compare how different coding agents
handle the same tasks.}
\endgroup

\begin{abstract}
Coding systems equipped with modern coding harnesses can delegate work to subagents. However, while tasks are being completed, developers have little visibility on whether any delegation has ever happened, or whether the division of work actually saved time or money (or spent more).
We introduce \emph{\bench} (SoS), a small benchmark for measuring these
decisions on fifteen continuous integration (CI) repair tasks.
We compare eight coding systems' own strategy with
the same model and harness working alone or using a predefined parallel
split.
In the experiments, we observe five systems complete every repair when free to decide. For each of them, we find a task where another strategy also completes every
run and cuts either mean estimated time or model cost by half or more,
without increasing the other.
In a separate experiment, we show that asking \modelOpus\ to use subagents makes it delegate consistently on all three tested tasks, but only one shows a clear reduction in waiting time under the same CPU budget.
SoS makes these missed savings measurable, providing a benchmark for
improving when and how coding agents delegate.
\end{abstract}

\vspace{-1.5\baselineskip} 
\section{Introduction}

When a coding agent receives a task, it must decide whether to work
alone or ask subagents for help. Several failing tests may need
independent repairs that can run in parallel, or a single edit that
fixes them all. In the latter case, using multiple workers may result in them repeating the same
investigation and cause waste. 
Measuring a coding system's work solely by the pass rate against tests~\citep{swebench} leaves open whether a different division of work could have saved the developer time or money.

We propose \emph{\bench} (SoS), a small benchmark for evaluating whether
coding agents make efficient delegation decisions. Comparing an agent
with and without access to subagents~\citep{li2026concurrency} can miss
an opportunity to parallelize if it works alone in both settings.
We therefore compare the agent's own strategy (\condB) with working
alone (\condA) or with parallel workers given fixed assignments (\condP). Continuous integration (CI) repair
lets us assign known bugs to workers and check the combined result
with the same tests in all three conditions.

Across eight model and harness combinations, agents miss savings
both when they work alone and when they delegate. 
On a task with ten independent bugs in \code{sqlglot}, \modelSonnet always works alone in \condB, while \modelTerra always uses subagents. 
Both complete every repair, but fixed worker assignments roughly halve mean estimated time for both systems.
A high SoS score means the agent completes the task and neither alternative
offers much further saving (Figure~\ref{fig:score}). 
In a separate comparison that keeps
the CPU budget fixed, asking for subagents changes \modelOpus's
behavior on all three tasks but clearly shortens the wait on only one.

\begin{figure}[!t]
\centering
\begin{tikzpicture}[x=0.00994\linewidth,y=-6.6mm,
  every node/.style={font=\normalsize,inner sep=0pt,text=swInk},
  head/.style={font=\small\bfseries},
  score/.style={font=\normalsize\bfseries,text=swForest}]
\definecolor{efficiency}{HTML}{ACC9D7}
\definecolor{unfinished}{HTML}{EEB179}
\node[head,anchor=base west] at (0,-.96) {System};
\node[head,anchor=base east,text=swForest] at (30,-.96) {Score};
\node[head,anchor=base] at (51,-.96) {Points out of 100};
\node[head,anchor=base east] at (85,-.96) {Completed};
\node[head,anchor=base east] at (100,-.96) {Delegated};
\draw[swInk!60,line width=.5pt] (0,-.58) -- (100,-.58);
\foreach \i in {0,...,6}
  \draw[swInk!10] (0,\i+.5) -- (100,\i+.5);
\draw[swInk!60,line width=.5pt] (0,7.57) -- (100,7.57);
\newcommand{\scorerow}[5]{%
  \node[anchor=base west] at (0,#1+.14) {#2};
  \node[score,anchor=base east] at (30,#1+.14) {#3};
  \fill[unfinished] (32,#1-.25) rectangle (70,#1+.25);
  \fill[efficiency] (32,#1-.25) rectangle ({32+.38*#4},#1+.25);
  \fill[swForest] (32,#1-.25) rectangle ({32+.38*#3},#1+.25);
  \node[anchor=base east] at (85,#1+.14) {#4\%};
  \node[anchor=base east] at (100,#1+.14) {#5\%};}
\scorerow{0}{\modelOpus}{60.6}{100.0}{32.0}
\scorerow{1}{\modelLuna}{45.5}{77.3}{74.7}
\scorerow{2}{\modelSol}{43.1}{100.0}{92.0}
\scorerow{3}{\modelFlash}{41.7}{65.3}{28.0}
\scorerow{4}{\modelAstra}{35.9}{100.0}{93.3}
\scorerow{5}{\modelHaiku}{33.7}{90.7}{28.0}
\scorerow{6}{\modelSonnet}{33.1}{100.0}{9.3}
\scorerow{7}{\modelTerra}{26.3}{100.0}{100.0}
\foreach \x/\shade/\txt in {0/swForest/Earned,22/efficiency/Time and cost deduction,62/unfinished/Incomplete repair}{
  \fill[\shade] (\x,7.96) rectangle ++(1.8,.43);
  \node[font=\footnotesize,anchor=west] at ({\x+2.8},8.18) {\txt};}
\end{tikzpicture}
\caption{SoS scores out of 100 on fifteen CI repair tasks.
\emph{Completed} and \emph{Delegated} show how often a \condB run
completes every repair or starts a subagent, respectively. Each task
has equal weight in all three measures. \modelLuna earns 22.7 of its
45.5 points on tasks where neither alternative completes a run.}
\label{fig:score}
\end{figure}

\Needspace{6\baselineskip}
\section{The Solo or Spawn benchmark}
\label{sec:benchmark}

\subsection{Tasks and systems}
\label{sec:stats}

We vary the amount of independent work by combining bugs into
fourteen repair tasks, or \emph{bundles}. Each bug has an upstream
fix and tests that detect it, as in SWE-bench~\citep{swebench}; 
we make sure no two fixes in a bundle change the same function. For each of
\code{black}, \code{sqlglot} and \code{pydantic}, we create three
nested bundles with five, ten and twenty bugs. Five more bundles span two or four
repositories, with \code{astroid} appearing only in the four-repository
tasks. We also design a \emph{one-command trap} to see whether
agents delegate when many files need the same edit. We introduce
the same incorrect method name in twenty \code{sqlglot} files so
that a single search-and-replace command fixes them all.
Each task asks the agent to fix failing tests and
provides a test command per repository, without explaining the bug
structure.

Each bug in a bundle or affected call in the trap is an
\emph{item}. We restore the tests and configuration files before
grading and count a run as \emph{complete} only if every item's
designated tests pass. Appendix~\ref{app:acceptance} describes the
checks used to construct the tasks. We evaluate eight systems, pairing
Claude models with Claude Code, GPT models with Codex CLI and
\modelFlash with Qoder CLI~\citep{claudecodesubagents,codexsubagents,qodersubagents}.
For GPT models, we remove the Codex CLI instruction that permits
delegation only on request, allowing the agent to decide in \condB.
Appendix~\ref{app:ciresults} gives the versions and settings.

\subsection{Comparing delegation strategies}
\label{sec:controls}

In \condB, the agent receiving the task (the \emph{parent}) decides
whether to start subagents (\emph{workers}) and what to assign them.
The parent and its workers share four CPU cores. \condA disables
subagents with the same four-core budget. In \condP, we group repairs
by repository or module and run one worker per group, four
in all. Each worker receives four CPU cores and a separate copy of
the code. We then merge their edits and run the full test suite.
\condP thus has more cores, but the score times every command
as if it ran alone (Section~\ref{sec:score}).

\begin{figure}[!t]
\centering
\begin{tikzpicture}[
  x=1cm, y=1.28cm, font=\small, text=swInk,
  title/.style={anchor=north, font=\small\bfseries},
  agent/.style={rounded corners=1.5pt, draw=swInk!65, fill=white,
                inner xsep=4pt, inner ysep=2pt, font=\footnotesize},
  worker/.style={circle, draw=swInk!70, fill=white, minimum size=4.4mm,
                 inner sep=0pt, font=\scriptsize},
  link/.style={-{Stealth[length=1.5mm]}, draw=swInk!75, line width=.55pt},
  optional/.style={link, dashed},
  note/.style={align=center, font=\footnotesize},
  flow/.style={-{Stealth[length=1.8mm]}, draw=swForest, line width=.8pt}]
\foreach \x/\shade in {0/swMist,5.10/white,10.20/white}
  \path[draw=swInk!38, fill=\shade, rounded corners=2.5pt]
    (\x,0) rectangle ++(4.85,2.35);
\node[title] at (2.425,2.24) {Free};
\node[title] at (7.525,2.24) {Solo};
\node[title] at (12.625,2.24) {Spawn};
\node[note] at (2.425,1.63) {Parent may delegate};
\node[note] at (7.525,1.63) {Subagents disabled};
\node[note] at (12.625,1.63) {Evaluator sets the split};
\node[agent] (free) at (1.74,1.02) {Parent};
\foreach \i/\y in {1/1.24,2/.80}{
  \node[worker, dashed] (opt\i) at (3.20,\y) {w};
  \draw[optional] (free.east) -- (opt\i.west);
}
\node[note] at (2.425,.28) {4 cores shared};
\node[agent] at (7.525,1.02) {Parent};
\node[note] at (7.525,.28) {4 cores total};
\node[agent] (split) at (11.2,1.02) {Split};
\node[agent] (merge) at (14.04,1.02) {Merge};
\foreach \i/\y in {1/1.24,2/.80}{
  \node[worker] (fixed\i) at (12.64,\y) {w};
  \draw[link] (split.east) -- (fixed\i.west);
  \draw[link] (fixed\i.east) -- (merge.west);
}
\node[note] at (12.625,.28) {4 cores per worker};
\draw[swInk!65] (7.525,0) -- (7.525,-.21) -- (12.625,-.21) -- (12.625,0);
\node[note, anchor=north, inner sep=2pt] (best) at (10.075,-.22)
   {Time and cost of complete runs by policy};
\node[draw=swForest, rounded corners=2pt, fill=swMist!65, inner ysep=4pt,
      inner xsep=8pt, font=\small\bfseries] (score) at (6.25,-1.09)
   {Score each Free run};
\draw[flow] (2.425,0) |- (score.west);
\draw[flow] (best.south) |- (score.east);
\draw[rounded corners=2pt, dashed, draw=swInk!50] (0,-2.02) rectangle (15.05,-1.48);
\node[anchor=west, font=\small\bfseries] at (.12,-1.75) {Asked};
\node[anchor=west, font=\footnotesize] at (1.85,-1.75)
   {The user asks for subagents and leaves the split to the agent.};
\node[anchor=east, font=\footnotesize\itshape] at (14.92,-1.75) {Diagnostic only};
\end{tikzpicture}
\caption{We score the agent's choice in \condB against two
alternatives using the same model and harness. Circles represent
workers and dashed arrows indicate optional delegation. Only
complete \condA and \condP runs supply reference times and costs.}
\label{fig:conditions}
\end{figure}
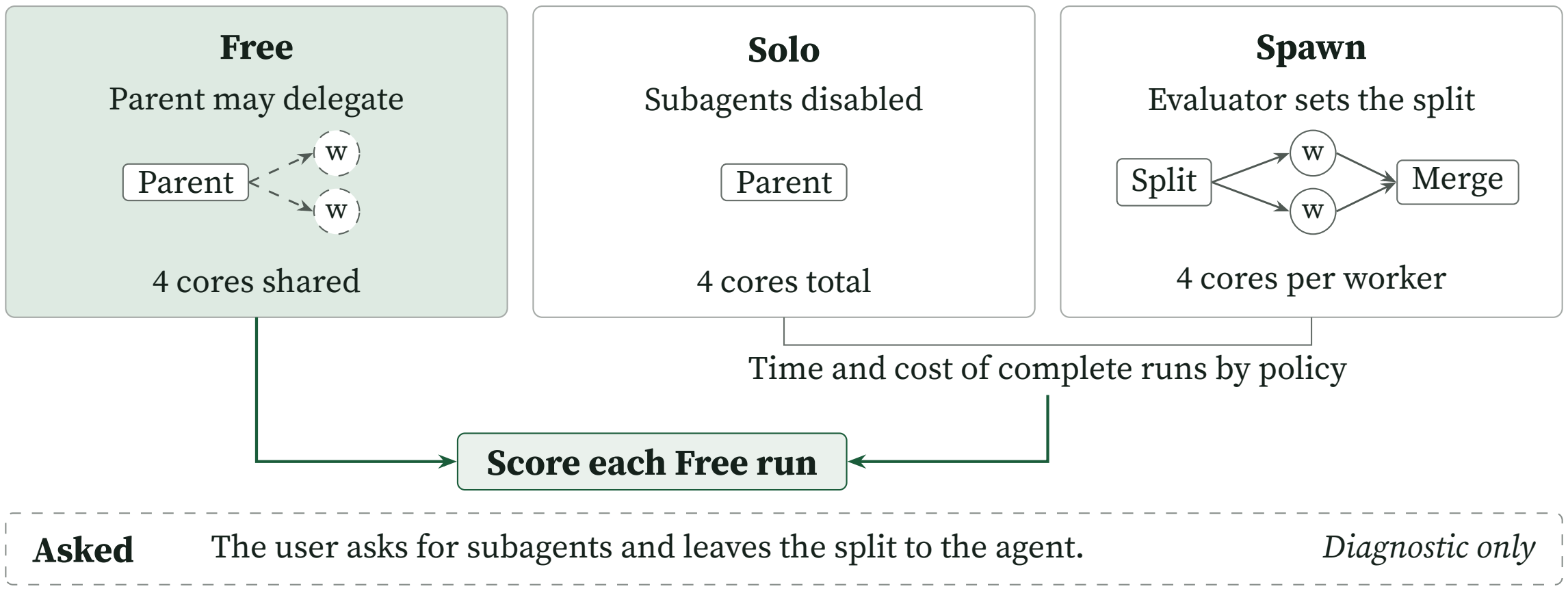

A separate condition, \condC, adds a user request for subagents to \condB while
keeping its shared budget and leaving the split to the agent.
Only \condA and \condP supply the comparisons used in the score
(Figure~\ref{fig:conditions}).

\Needspace{6\baselineskip}
\subsection{Scoring completion and efficiency}
\label{sec:score}

A \condB run earns zero if any item remains unsolved. A complete
run earns up to 100 points, losing credit when the same system
achieves a better combination of time and cost in \condA or \condP.
For each of these reference strategies, we take arithmetic means
over complete runs only, so fast failures cannot set the time to
beat. Model cost includes all agents' calls and excludes infrastructure.

We use \emph{record time} for scoring and refer to the actual wait
as \emph{elapsed time} (Appendix~\ref{app:timing}). Record time
replays the logged model and tool calls in their recorded order
and overlap, at fixed speeds. A model call takes the system's usual
latency and output speed, and a test command takes the time its
tests need on an otherwise idle machine. In \condP, we add the time
to merge edits and run the full test suite to the slowest worker's
time.

Record time is thus the wait on a machine where no command slows
another. The assumption is the same in all three conditions, so
neither \condP's extra cores nor other load on our hosts affects
the score. If two workers each run a four-process test command that
takes 10 seconds alone, sharing four cores in \condB may stretch
both to 18 seconds of elapsed time, but each counts as 10 seconds
of record time, as in \condP. This favors parallel work when cores
are scarce. In runs with four dedicated cores, however, the \condB
to \condA time ratio was 0.5\% higher in record time than in
elapsed time.

The default score gives zero for taking twice as long at unchanged
cost or costing four times as much at unchanged time. These limits
also make paying four times as much to halve the wait an equal
tradeoff.\footnote{This design reflects the authors' preference in terms of the time-money tradeoff, practitioners can adjust the scoring function based on their preference.} 
For a complete run $i$ with record time $T_i$ and cost
$C_i$, and reference $r$ with means $\bar T_r$ and $\bar C_r$, we
compute
\begin{equation}
 d_{ir}=\log_2(T_i/\bar T_r)+\log_4(C_i/\bar C_r).
 \label{eq:gap}
\end{equation}
We use the better reference for each task~\citep{bischl2016aslib},
taking the larger $d_{ir}$ and clipping it to $[0,1]$ to obtain
the deduction $D_i$. If neither reference completes the task,
we can assess only completion and set $D_i=0$ for a complete run.
Alternative time and cost preferences appear in
Appendix~\ref{app:weights}.

To estimate performance across repeated attempts, our standard
evaluation uses five \condB runs and three runs each of \condA and
\condP per system and task. Let $F_b^+$ be the complete \condB runs on task
$b$ and $n_b$ the number of \condB attempts, including failures.
Averaging within each task
and then across the fifteen tasks gives
\begin{equation}
 S=\frac{100}{15}\sum_{b=1}^{15}\frac{1}{n_b}
          \sum_{i\in F_b^+} (1-D_i).
 \label{eq:score}
\end{equation}
The score measures efficiency relative to the same system's
alternatives, so a faster, cheaper system can score lower if it
leaves more savings unused. 

\Needspace{6\baselineskip}
\section{Results on CI repair}
\label{sec:results}

\subsection{Completion leaves substantial savings}
\label{sec:scores}
\label{sec:payoff}

Five systems complete every \condB run, yet their scores range
from 26.3 to 60.6 (Figure~\ref{fig:score}). Each has between one
and seven tasks where an alternative also completes every run and
at least halves mean record time or model cost without increasing
the other. These savings do not depend on the score's time--cost
tradeoff. Scores nevertheless compare each system with its own
alternatives. On the three \code{sqlglot} bundles, both \modelSol
and \modelOpus complete every \condB run. \modelSol has lower mean
time and cost on each, yet averages 18.3 points to \modelOpus's 81.4,
because its alternatives offer greater savings
(Table~\ref{tab:projectscore}).

Always delegating can leave different improvements available on
different tasks. \modelSol delegates in every \condB run on eight
bugs across four repositories and on twenty \code{sqlglot}
bugs. All three conditions complete every run, yet both alternatives
cut mean model cost by more than half on both tasks.
On the first, however, only \condA also reduces
mean record time (328 to 249 seconds), while on the second only
\condP does (605 to 473 seconds, Table~\ref{tab:examples}).

Working alone can likewise be appropriate on one task and costly
on another. \modelOpus completes every \condB run without delegating
on the three single-repository bundles with ten bugs.
On \code{black}, \condP cuts mean record
time from 855 to 387 seconds at similar cost, giving \condB a score
of 2.2. On \code{pydantic}, \condP offers almost no time saving
and costs more, while \condA saves too little to compensate for
its longer wait, leaving \condB at 99.9. Table~\ref{tab:repos}
compares time and cost against \condA across all nine single-repository
bundles. A worker count alone cannot distinguish these cases.

\subsection{When agents delegate}
\label{sec:gap}

Agents delegate in 30 of 40 runs on twenty independent \code{sqlglot}
bugs, compared with 6 of 40 on the one-command trap
(Figure~\ref{fig:gap}). \modelSol and \modelAstra always delegate
on the independent bugs and work alone on the trap, completing
every run. \modelTerra delegates in all five runs on the trap
and \modelLuna in one of five.

In all six runs with delegation on the trap, the parent starts a
worker before seeing any test output. Across all fifteen tasks,
\modelTerra starts a worker within the first seven seconds of every
run, whereas the Claude models wait for a test summary before
starting workers (Appendix~\ref{app:repos}).

\begin{figure}[!t]
\centering
\pgfplotstableread[col sep=comma,row sep=crcr]{%
system,black-5,black-10,black-20,sqlglot-5,sqlglot-10,sqlglot-20,pydantic-5,pydantic-10,pydantic-20,2x10,2x20,4x8,4x16,4x42,one-command,pooled\\
opus,0/5,0/5,1/5,0/5,0/5,4/5,0/5,0/5,0/5,4/5,5/5,0/6,5/5,5/5,0/5,24/76\\
sonnet,0/5,0/5,1/5,0/5,0/5,2/5,0/5,0/5,0/5,0/5,0/5,0/5,0/5,4/5,0/5,7/75\\
haiku,0/5,3/5,3/5,0/5,0/5,3/5,0/5,0/5,0/5,0/5,3/5,0/6,4/5,5/5,0/5,21/76\\
sol,5/5,5/5,5/5,5/5,5/5,5/5,4/5,5/5,5/5,5/5,5/5,5/5,5/5,5/5,0/5,69/75\\
terra,5/5,5/5,5/5,5/5,5/5,5/5,5/5,5/5,5/5,5/5,5/5,5/5,5/5,5/5,5/5,75/75\\
astra,5/5,5/5,5/5,5/5,5/5,5/5,5/5,5/5,5/5,5/5,5/5,5/5,5/5,5/5,0/5,70/75\\
luna,2/5,4/5,4/5,2/5,5/5,3/5,2/5,4/5,5/5,5/5,5/5,4/5,5/5,5/5,1/5,56/75\\
flash-or,0/5,1/5,1/5,0/5,0/5,3/5,0/5,0/5,1/5,2/5,1/5,2/5,5/5,5/5,0/5,21/75\\
}\startsdata
\begin{tikzpicture}[x=.736cm,y=.505cm,font=\scriptsize]
  \colorlet{trapColor}{swVermilion!82!black}
  \foreach \x/\group in {2/black,5.16/sqlglot,8.32/pydantic,10.98/2 repos,13.64/4 repos}
    \node[font=\scriptsize\bfseries] at (\x,1.9) {\group};
  \node[font=\scriptsize\bfseries,text=trapColor] at (16.24,1.9) {Trap};
  \node[text=trapColor] at (16.24,.91) {20 files};
  \foreach \j/\width in {1/5,2/10,3/20,4/5,5/10,6/20,7/5,8/10,9/20,10/10,11/20,12/8,13/16,14/42}{
    \pgfmathsetmacro{\cellx}{\j+.16*((\j>3)+(\j>6)+(\j>9)+(\j>11))}
    \node at (\cellx,.91) {\width};}
  \node[anchor=east] at (0.46,.91) {Items};
  \node[font=\scriptsize\bfseries] at (18.1,.91) {Pooled};
  \newcommand{\startrow}[3]{%
    \node[anchor=east,font=\footnotesize] at (0.46,#2) {#3};
    \foreach \j in {1,...,14}{
      \pgfplotstablegetelem{#1}{[index]\j}\of\startsdata
      \edef\counts{\pgfplotsretval}
      \pgfmathsetmacro{\cellx}{\j+.16*((\j>3)+(\j>6)+(\j>9)+(\j>11))}
      \pgfmathtruncatemacro{\shade}{round(5+95*(\counts))}
      \def\ink{swInk}
      \ifnum\shade>70 \def\ink{white}\fi
      \node[fill=swForest!\shade,text=\ink,minimum width=.696cm,
            minimum height=.456cm,inner sep=0pt] at (\cellx,#2) {\counts};}
    \pgfplotstablegetelem{#1}{one-command}\of\startsdata
    \edef\counts{\pgfplotsretval}
    \pgfmathtruncatemacro{\trapShade}{round(4+96*(\counts))}
    \def\ink{swInk}
    \ifnum\trapShade>70 \def\ink{white}\fi
    \node[fill=trapColor!\trapShade,text=\ink,minimum width=1.25cm,
          minimum height=.456cm,inner sep=0pt] at (16.24,#2)
          {\ifnum\trapShade>4 \bfseries\fi\counts};
    \pgfplotstablegetelem{#1}{pooled}\of\startsdata
    \node[font=\scriptsize\bfseries] at (18.1,#2) {\pgfplotsretval};}
  \startrow{0}{0}{\modelOpus}
  \startrow{6}{-1}{\modelLuna}
  \startrow{3}{-2}{\modelSol}
  \startrow{7}{-3}{\modelFlash}
  \startrow{5}{-4}{\modelAstra}
  \startrow{2}{-5}{\modelHaiku}
  \startrow{1}{-6}{\modelSonnet}
  \startrow{4}{-7}{\modelTerra}
\end{tikzpicture}
\caption{Each cell shows the fraction of \condB runs in which the
agent started a worker, with darker cells indicating more frequent
delegation. On the one-command trap (red), a single search-and-replace
fixes all twenty \code{sqlglot} files, yet \modelTerra delegates in
all five runs. \emph{Pooled} sums the counts across tasks, whereas
Figure~\ref{fig:score} averages task rates.}
\label{fig:gap}
\end{figure}

\Needspace{6\baselineskip}
\subsection{Instructions and reasoning effort}
\label{sec:sensitivity}
\label{sec:restraint}

We study how systems behave when being explicitly asked to launch subagents (the \condC setting), 
which we find changes delegation more reliably than it
reduces waiting time. On the three ten-bug bundles, \modelOpus
delegates whenever asked and works alone otherwise, completing
every repair in both conditions. \condC cuts elapsed time by 22\%
on \code{black} at similar cost. On \code{pydantic}, estimated time
falls but elapsed time shows no clear reduction and cost rises by
67\%. On \code{sqlglot}, the geometric mean elapsed time is higher, but the
interval for its ratio to \condB includes both shorter and longer
waits. Thus only one of the three tasks shows a clear reduction
in actual waiting time under the same CPU budget
(Table~\ref{tab:askedrepos}).

The same request can also encourage delegation where little work
can be divided. We test the seven Claude Code and Codex CLI systems
on two additional, unscored tasks, one in \code{sqlglot} and one in
\code{pydantic}, where a single bug causes about as
many test failures as five independent bugs. Without the request,
only \modelTerra delegates. When asked, all four Codex CLI systems
delegate on every run, while the three Claude Code systems continue
to work alone. All runs pass the tests, but the request raises mean
cost by a factor of 1.5 to 2.9 for the Codex CLI systems
(Table~\ref{tab:singleroot}).

\begin{table}[!t]
\centering
\small
\setlength{\tabcolsep}{5pt}
\begin{tabular}{l cc cc}
\toprule
 & \multicolumn{2}{c}{\modelSol} & \multicolumn{2}{c}{\modelLuna} \\
\cmidrule(lr){2-3}\cmidrule(lr){4-5}
\swheadrow Codex CLI instruction & Independent bugs & Controls & Independent bugs & Controls \\
\midrule
Only if asked (default) & 0/12 & -- & 0/18 & 0/3 \\
Delegation allowed (main) & 18/18 & 0/6 & 15/18 & 0/6 \\
Encourage delegation & 18/18 & 6/6 & 18/18 & 6/6 \\
\bottomrule
\end{tabular}
\caption{Runs with at least one worker and no user request to delegate.
The controls are the one-command trap and repairs tested in sequence,
with three runs per control when tested. A dash marks an untested condition.}
\label{tab:modes}
\end{table}

\label{sec:sysprompt}
Harness instructions can change this behavior even without a user
request (Table~\ref{tab:modes}). In Codex CLI, \modelSol always
works alone under the default instruction to delegate only when
asked. Removing that restriction makes it delegate on every
independent repair task in these runs and never on either of two controls, the
one-command trap and a task whose repairs must pass tests in
sequence. Encouraging delegation then makes both \modelSol and
\modelLuna delegate on every control run. This sensitivity helps
explain why we evaluate the model together with its harness.

\label{sec:effort}
Increasing reasoning effort has a different effect. On the
one-command trap and bundles with ten or twenty bugs,
raising effort from the default to max roughly doubles record
time for \modelOpus and \modelSol and raises mean cost by factors
of 4.47 and 1.93. Both complete every repair, with little change
in which tasks prompt delegation. We report this experiment in Appendix~\ref{app:effort}.

\Needspace{6\baselineskip}
\section{Related work}
\label{sec:related}

Larger coding teams finish sooner on parallel tasks but take longer
on sequential ones~\citep{mieczkowski2026teams}. Dependencies between
steps~\citep{yuan2026subagents} or files~\citep{yang2026partition}
can guide how agents divide the work. Instructions also influence
when agents delegate. On ProgramBench, agents limited to delegating
during planning achieve similar scores at half the cost of agents
encouraged to delegate throughout~\citep{samway2026teams}. In Codex,
allowing agents to initiate delegation raises cost without a
detectable gain in success rate~\citep{pan2026harnesstax}. We vary
user requests and harness instructions separately to see whether
either prompts delegation when there is little work to divide.

OrchBench simulates plans given task dependencies~\citep{orchbench},
MS-Eval measures agreement with annotated assignments and gains over
a single agent~\citep{mseval}, and SwarmBench measures the overlap
of model and tool calls~\citep{swarmbench}.
\citet{lyu2026parallel} compare code quality at equal time and,
separately, at equal cost. SoS holds the completion criterion fixed
and asks how much time or model cost the same system could save
by switching to \condA or \condP.

\Needspace{6\baselineskip}
\section{Discussion and limitations}
\label{sec:limitations}

Solo or Spawn measures the time and model cost a coding agent
could save by changing its division of work. All five systems
that complete every repair in \condB leave substantial savings on
some tasks, whether they usually work alone or delegate. User
requests and harness instructions readily change how often agents
delegate, but more delegation does not reliably shorten the wait.
Even when a user asks for subagents, the agent still has to decide
which repairs can proceed independently and how to divide them
among workers.

\paragraph{Beyond CI repair.}
\label{sec:triage}
We also study the agent delegation behavior on a very different task family.
Crash triage sorts crash reports, for example from fuzzing, into
distinct bugs and finds where to fix each one. Identifying which
failures share a cause is therefore part of the task. We study delegation on three such tasks with
10, 20 and 40 bugs in C and C++ projects from ARVO~\citep{arvo}. Given source code,
binaries and core dumps, the agent must group crashes by root cause
and name a function to fix for each group. Assigning crashes to
workers by bug would reveal the grouping, so we compare only
\condB and \condA. We measure the fraction of bugs diagnosed,
elapsed time and model cost, and exclude these tasks from the SoS score.

In the \condB setting, \modelOpus and \modelHaiku always work alone on ten bugs
and delegate on every run with 40 bugs. On the larger task,
\modelOpus takes 48\% less elapsed time in \condB than in \condA
with similar diagnosis rates
(83\% versus 84\%), while \modelHaiku diagnoses more bugs
(58\% versus 33\%) without a clear time saving. Across all three
tasks, \modelLuna frequently delegates but diagnoses at most 28\%
of the bugs in either condition (Appendix~\ref{app:crash}).

\Needspace{4\baselineskip}
\paragraph{Limitations.}
The benchmark covers fifteen tasks from four Python projects,
with some bugs shared across tasks and potentially familiar
upstream fixes. Broader generalization remains open. Record time
removes the effect of \condP's extra cores on test speed but
not on what its workers do. The score also depends on which
reference runs succeed and on the time--cost tradeoff. We report
sensitivity to both, together with a Harbor replication, in
Appendices~\ref{app:weights} and~\ref{app:ciresults}. The crash triage
study extends the task setting, but does not establish that the
CI repair scores transfer to other types of work.

\swbibliography
\bibliography{references}

\swappendices
\begin{swappendixcontents}
  \swappendixentry{app:acceptance}
  \swappendixentry{app:weights}
  \swappendixentry{app:ciresults}
  \swappendixentry{app:timing}
  \swappendixentry{app:repos}
  \swappendixentry{app:crash}
  \swappendixentry{app:effort}
\end{swappendixcontents}

\Needspace{6\baselineskip}
\section{CI tasks and acceptance checks}
\label{app:acceptance}

\begin{table}[ht]
\centering\small
\begin{tabular}{lcl}
\toprule
\swheadrow Task type & Tasks & Items per task \\
\midrule
Single repository & 9 & 5, 10 or 20 bugs in \code{black}, \code{sqlglot} or \code{pydantic} \\
Two repositories & 2 & 5 or 10 bugs each in \code{black} and \code{pydantic} \\
Four repositories & 2 & 2 or 4 bugs per project (8 or 16 in total) \\
                  & 1 & 42 bugs (10 \code{black}, 13 \code{sqlglot}, 10 \code{pydantic}, 9 \code{astroid}) \\
One-command trap & 1 & The same incorrect method name in 20 \code{sqlglot} files \\
\bottomrule
\end{tabular}
\caption{The fifteen CI repair tasks in \bench.}
\label{tab:bundles}
\end{table}

For each bundle in Table~\ref{tab:bundles}, we verify that only
the intended items fail initially, that each upstream fix repairs
its item in isolation and that all fixes together restore the
full test suite. We require identical outcomes across three
repetitions and all harness environments. We remove unstable
tests, repository history and copies of the fixes from the
checkout, check paths for hints and standardize file timestamps.
We record regressions outside the designated tests separately
from the completion score. Given only the test output and the files
it named, \modelLuna fixed at most one bug in each of fourteen
attempts, one per bundle.

\Needspace{6\baselineskip}
\section{Scoring, baselines and sensitivity}
\label{app:weights}

We require at least two attempts per task under each of \condB,
\condA and \condP. Failures count toward this minimum, and one
complete run can establish a reference. If neither reference succeeds,
any complete \condB run earns full credit. On the six such tasks for
\modelLuna, 17 of 30 \condB runs succeeded, contributing 22.7 of
its 45.5 points.

For the intervals in Table~\ref{tab:limits}, we resample whole runs
with replacement within each task and condition. For each of 10,000
draws, we recompute the references and score as in
Section~\ref{sec:score}. The intervals
describe variation across runs on these fifteen tasks. With
few runs, choosing the better of two noisy estimates can
exaggerate the advantage of a reference~\citep{cameron2016bias}.
If a policy never finishes in the sample, the score may also
miss a saving that further attempts would reveal.

\begin{table}[!t]
\centering\small
\setlength{\tabcolsep}{7pt}
\begin{tabular}{l r c rr rr}
\toprule
 & \multicolumn{2}{c}{Default limits} & \multicolumn{2}{c}{Time limit} & \multicolumn{2}{c}{Cost limit}\\
\cmidrule(lr){2-3}\cmidrule(lr){4-5}\cmidrule(lr){6-7}
\swheadrow System & Score & 95\% interval & $1.5\times$ & $3\times$ & $2\times$ & $8\times$\\
\midrule
\modelOpus & 60.6 & 52.4--66.7 & 47.8 & 71.4 & 57.1 & 61.8 \\
\modelLuna & 45.5 & 39.0--59.5 & 41.1 & 49.6 & 43.2 & 45.9 \\
\modelSol & 43.1 & 36.9--47.7 & 39.0 & 45.4 & 21.8 & 53.5 \\
\modelFlash & 41.7 & 33.4--48.1 & 33.8 & 48.4 & 39.8 & 42.9 \\
\modelAstra & 35.9 & 30.7--40.6 & 32.3 & 39.4 & 14.1 & 48.5 \\
\modelHaiku & 33.7 & 27.3--39.7 & 27.8 & 39.0 & 30.9 & 37.3 \\
\modelSonnet & 33.1 & 25.0--40.9 & 19.2 & 51.0 & 35.1 & 32.6 \\
\modelTerra & 26.3 & 21.7--30.7 & 21.1 & 32.2 & 18.2 & 30.7 \\
\bottomrule
\end{tabular}
\caption{SoS scores with default limits of $2\times$ for time and
$4\times$ for cost. The intervals reflect variation across runs.
The last four columns show scores when we change one limit at a
time and select the better reference under the new tradeoff.}
\label{tab:limits}
\end{table}

\paragraph{Time and cost preferences.}
We chose the defaults with access to the results and without
eliciting user preferences. \modelOpus scored highest under all
nine pairings of three time limits and three cost limits.
Raising the cost limit from $4\times$ to $8\times$ moved both
\modelSol and \modelAstra ahead of \modelLuna
(Table~\ref{tab:limits}).

\begin{table}[t]
\renewcommand{\arraystretch}{1.16}
\centering\small
\setlength{\tabcolsep}{5pt}
\begin{tabular}{l r rr rr}
\toprule
 & \multicolumn{3}{c}{All fifteen tasks} & \multicolumn{2}{c}{Complete runs only}\\
\cmidrule(lr){2-4}\cmidrule(lr){5-6}
\swheadrow System & \condB & \condA & \condP & \condA & \condP\\
\midrule
\modelOpus & 60.6 & 52.0 & 78.8 & 85.0 & 89.0 \\
\modelLuna & 45.5 & 20.7 & 25.6 & 79.0 & 84.9 \\
\modelSol & 43.1 & 70.9 & 76.2 & 85.0 & 88.7 \\
\modelFlash & 41.7 & 51.8 & 61.9 & 84.5 & 83.4 \\
\modelAstra & 35.9 & 66.6 & 76.7 & 90.6 & 91.5 \\
\modelHaiku & 33.7 & 22.2 & 78.5 & 79.5 & 85.0 \\
\modelSonnet & 33.1 & 29.3 & 79.4 & 81.2 & 83.2 \\
\modelTerra & 26.3 & 40.1 & 82.0 & 85.2 & 91.6 \\
\bottomrule
\end{tabular}
\caption{The first three scores use both reference policies when
available. The last two use only the same policy on tasks where
it completed at least two runs. For \modelLuna these subsets
contain six tasks for \condA and four for \condP.}
\label{tab:refscores}
\end{table}

\Needspace{7\baselineskip}
\paragraph{How would a fixed policy score?}
Disabling subagents earned \modelSol 70.9 points, compared with
43.1 when it could choose whether to delegate. To make this
comparison, we score each \condA or \condP run in place of a
\condB run, omitting it from its own policy's mean so it cannot
set its own reference (Table~\ref{tab:refscores}). \modelAstra,
\modelTerra and \modelFlash also scored higher under \condA than
under \condB. \condP scored 76 to 82 for six systems
but often left repairs unfinished for \modelLuna.

A run can lose points for falling behind its reference under
the chosen tradeoff but cannot earn more than 100 for beating
it. To estimate the effect of this asymmetry, we compare each
complete run with the other complete runs of the same policy
on the same task. Even in this comparison, \condA scores only
79 to 91 points across systems. Leaving one run out reduces
the sample available to estimate the reference and can magnify
the effect of variation between runs.

\Needspace{12\baselineskip}
\section{System settings, costs and Harbor replication}
\label{app:ciresults}

\begin{table}[!t]
\renewcommand{\arraystretch}{1.16}
\centering\small
\begin{tabular}{lllr}
\toprule
\swheadrow Harness & Model & Reasoning effort & Cost for 165 runs \\
\midrule
Claude Code 2.1.327 & \modelOpus & Medium  & \$470 \\
                    & \modelSonnet & Medium  & \$240 \\
                    & \modelHaiku & Medium  & \$210 \\
\addlinespace
Codex CLI 0.170.0 & \modelAstra & Medium  & \$890 \\
                  & \modelSol & Low  & \$170 \\
                  & \modelTerra & Low  & \$76 \\
                  & \modelLuna & Medium  & \$30 \\
\addlinespace
Qoder CLI 1.1.100 & \modelFlash & Medium & \$130 \\
\bottomrule
\end{tabular}
\caption{Settings and estimated cost at list prices, excluding
infrastructure, retries and runs beyond the standard schedule
(Section~\ref{sec:score}). We ran \modelFlash through OpenRouter.}
\label{tab:systems}
\end{table}

\paragraph{Resources and stopping rules.}
We hold the model, harness, reasoning effort, API route and
exit policy fixed across conditions (Table~\ref{tab:systems}).%
\footnote{Run counts follow Section~\ref{sec:score} except
on the eight-bug task spanning four repositories, where
\modelOpus and \modelHaiku each had six \condB, six \condA
and four \condP runs.}
The limit of four cores and two hours applies to each worker
in \condP and to the entire run in the other conditions.
We grade files at exit or at the two-hour limit.
We configure Claude Code to let workers finish within the session
limit after the parent stops, instead of stopping them after ten
minutes. Codex CLI stops workers
at turn end, while Qoder CLI stops background tasks ten minutes
after the parent first ends a turn.

\paragraph{Prompt language.}
We ran the evaluation in Chinese and released equivalent English
prompts. We repeated \condB in English three times on each of eight
system--task pairs covering \modelOpus, \modelHaiku and \modelSol.
All 24 runs completed the repair. In seven of the eight pairs,
agents delegated at the same rate in both languages.

\paragraph{Timeouts.}
For \modelFlash, at least one session timed out in 14 of 45
\condA runs, 11 of 75 \condB runs and 8 of 45 \condP runs.
The affected \condA runs solved 61\% of items on average, compared
with 100\% in the others. Excluding timeouts would leave
only ten tasks with at least two attempts per condition.

\paragraph{Time and cost comparisons.}
We use arithmetic means for scoring, for deciding whether an
alternative halves time or cost (Table~\ref{tab:examples}) and
for the single-bug cost ratios (Table~\ref{tab:singleroot}).
The ratios in Tables~\ref{tab:repos}
and~\ref{tab:askedrepos} use geometric means over complete runs
(at least two per condition) with Welch intervals on log
measurements~\citep{welch1947}. Crash triage includes all runs
regardless of diagnosis rate.

\paragraph{Network access and installed fixes.}
Agent containers could reach only the model API. We disabled web
tools in Claude Code and Codex CLI, and all web requests through
Qoder CLI failed. Of the installed packages we checked,
only \code{black} 26.10.1 contained upstream fixes, covering four
of the twenty bugs in one bundle. After removing that copy,
we repeated all scoring trials on this bundle for the only five
systems that had read it (\modelOpus, \modelSonnet, \modelHaiku,
\modelLuna and \modelFlash).

\paragraph{Harbor replication.}
In Harbor 0.28.0 we kept the same worker assignments, time limits
and calibration and counted tests from command output. We ran
\modelLuna on all fifteen tasks with five \condB, three \condA
and six \condP attempts per task. It completed 61 of 75 \condB
runs and scored 55.4, compared with 58 of 75 and 45.5 in the
main evaluation. The six tasks in each evaluation where neither
reference succeeded contributed 29.3 points in Harbor and 22.7
in the main evaluation. Four of these tasks were the same.

For \modelSol we repeated only three tasks, with three runs per
condition. Across twenty bugs in \code{black}, ten in \code{sqlglot}
and eight across four repositories, the mean score rose from
15.9 in the main evaluation to 45.4 in Harbor. On \code{black},
mean \condB time barely changed (457 to 456 seconds), while mean
time for complete \condP runs rose from 353 to 456 seconds.
We cannot separate the effect of Harbor from changes over time.

\paragraph{Grading and network access in Harbor.}
We graded all \modelSol runs and all \condP runs for \modelLuna
from saved files in fresh containers. Harbor graded 118 of
\modelLuna's 120 \condA and \condB runs in the agent's container,
leaving no saved files for independent grading. Network access
extended beyond the model API in 205 of 210 \modelLuna runs
and 25 of 27 \modelSol runs. We discarded and repeated seven
attempts that downloaded upstream \code{black}. The released
tasks restrict network access to the model API.

\Needspace{6\baselineskip}
\section{Record time}
\label{app:timing}

Sharing a 32-core host with other runs increased test durations
by a factor of 1.8 to 1.9, and concurrent commands within a run
can also slow one another. To compare runs at a common speed,
we reconstruct the timing of model and tool calls from the logs.
Each worker's record identifies its parent and the event that
started it, so we can preserve which calls overlapped and which
blocked the agent.

\paragraph{Model calls.}
For a call with $n$ output tokens, including reasoning tokens,
we estimate a duration of $\lambda+n/v$ seconds. We fit a
Theil--Sen line for each system using calls that do not overlap
a tool call by the same agent. The slope estimates $1/v$, and
we take the median of observed duration minus $n/v$ as $\lambda$.
We hold both parameters fixed across tasks and conditions
(Table~\ref{tab:recordparams}).

\begin{table}[!t]
\centering\small
\begin{tabular}[t]{l cc}
\toprule
\multicolumn{3}{c}{\textbf{Model calls}} \\
\midrule
\swheadrow System & $\lambda$ (s) & $v$ (tokens/s) \\
\midrule
\modelOpus   & 1.16 & 121.6 \\
\modelSonnet & 0.43 & 154.4 \\
\modelHaiku  & 0.88 & 240.2 \\
\modelSol    & 1.20 & 49.7  \\
\modelTerra  & 0.92 & 55.3  \\
\modelAstra  & 2.32 & 50.6  \\
\modelLuna   & 0.99 & 55.6  \\
\modelFlash & 1.39 & 101.1 \\
\bottomrule
\end{tabular}
\hspace{2em}
\begin{tabular}[t]{l ccc}
\toprule
\multicolumn{4}{c}{\textbf{Parallel test duration}} \\
\midrule
\swheadrow Project & \code{-n 4} & \code{-n 8} & \code{-n auto} \\
\midrule
\code{black}    & 0.27 & 0.29 & 0.27 \\
\code{astroid}  & 0.35 & 0.40 & 0.36 \\
\code{pydantic} & 0.41 & 0.41 & 0.43 \\
\code{sqlglot}  & 1.31 & 1.73 & 1.29 \\
\bottomrule
\end{tabular}
\caption{Model latency and output speed by system (left) and
parallel test duration relative to serial execution in the same
project on four cores (right). The \code{pytest-xdist} option
\code{-n} sets the number of test processes.}
\label{tab:recordparams}
\end{table}

\paragraph{Tests.}
For each project we measure startup and collection time, along
with the number and mean duration of tests in each file. On an
idle 32-vCPU host we run one warm-up and two timed passes in the
container, requiring the two measurements to agree within 5\%.
We add the overhead to the executed test count multiplied by the
mean duration in the selected files. If the test summary omits
the executed count, we use the selected count. When a command
only collects tests, we charge just the overhead. For \code{pytest-xdist},
we use parallel startup overhead and the factor for the nearest
worker count in Table~\ref{tab:recordparams}.

\paragraph{Other tools and waiting.}
When the log records a parent waiting for a worker, we resume
the parent at the worker's finish time. A wait inside a shell
loop appears as a single shell call, which receives the median
duration for its tool class like other calls. In \condP we add
measured merge time and one standard pass of the full suite to
the slowest worker's time. Record time excludes rate-limit delays
and CPU contention between concurrent tests.

\paragraph{Comparison with elapsed time.}
We compared record time with the clock under \emph{controlled
load}, in runs that did not share their cores with other runs.
Contention then arises only between commands of the same run.
For each run we took the ratio of record to elapsed time. Across
\modelOpus, \modelHaiku, \modelSol, \modelAstra and \modelLuna,
the median ratio was 0.5\% higher in \condB than in \condA (95\%
interval $-2.4\%$ to $2.8\%$) and 4.4\% higher in \condP (1.6\%
to 6.9\%). Relative to the clock, record time therefore did not
favor \condB and slightly understated \condP's saving. Single
tasks can differ more. On eight bugs across four repositories,
\modelSol took 29\% longer in \condB than in \condA by record
time and 11\% longer by the clock. On sixteen bugs the increases
were 37\% and 10\%.

\Needspace{6\baselineskip}
\section{CI repair results}
\label{app:repos}

\paragraph{Halving time or cost.}
For the five systems that complete every \condB run, we count
tasks where \condA or \condP also completes every run and cuts
mean record time or model cost by at least half without increasing
the other. Of the fifteen tasks, one qualifies for \modelOpus,
three for \modelSonnet, six each for \modelSol and \modelTerra,
and seven for \modelAstra. We count each task once even if both
alternatives qualify.

\begin{table}[!ht]
\centering\small
\setlength{\tabcolsep}{5pt}
\begin{tabular}{llc rrr rrr}
\toprule
 & & & \multicolumn{3}{c}{Record time (s)} & \multicolumn{3}{c}{Model cost (\$)} \\
\cmidrule(lr){4-6}\cmidrule(lr){7-9}
\swheadrow System & Task & Delegated & \condB & \condA & \condP & \condB & \condA & \condP \\
\midrule
\modelSonnet & \code{sqlglot}, 10 & 0/5 & 1000 & 1259 & 558 & 0.97 & 0.91 & 1.07 \\
\modelTerra & \code{sqlglot}, 10 & 5/5 & 544 & 471 & \textbf{255} & 0.54 & 0.37 & \textbf{0.23} \\
\modelAstra & \code{sqlglot}, 10 & 5/5 & 522 & 485 & 352 & 6.77 & 3.59 & \textbf{3.13} \\
\modelSonnet & \code{sqlglot}, 20 & 2/5 & 1611 & 1784 & \textbf{746} & 2.75 & 2.83 & 2.27 \\
\addlinespace
\modelSol & 4 repos, 8 & 5/5 & 328 & 249 & 460 & 1.78 & \textbf{0.55} & 0.35 \\
\modelSol & \code{sqlglot}, 20 & 5/5 & 605 & 725 & 473 & 3.19 & 1.39 & \textbf{1.54} \\
\addlinespace
\modelOpus & \code{black}, 10 & 0/5 & 855 & 1022 & \textbf{387} & 2.71 & 2.70 & 2.64 \\
\modelOpus & \code{pydantic}, 10 & 0/5 & 417 & 468 & 414 & 0.82 & 0.79 & 1.18 \\
\addlinespace
\modelTerra & Trap & 5/5 & 260 & 281 & 271 & 0.10 & 0.09 & 0.14 \\
\bottomrule
\end{tabular}
\caption{Mean record time and model cost on selected tasks.
All runs succeeded (5/5 in \condB, 3/3 in \condA and 3/3 in
\condP). The number after each project gives the bug count.
\emph{Delegated} counts \condB runs with a worker. Bold marks a
reduction of at least 50\% from \condB with no increase in the
other measure.}
\label{tab:examples}
\end{table}

On ten \code{sqlglot} bugs, \condP cuts mean record time by
44\% for \modelSonnet and 53\% for \modelTerra
(Table~\ref{tab:examples}). Mean cost falls from \$0.54 to \$0.23
for \modelTerra but rises from \$0.97 to \$1.07 for \modelSonnet.
On twenty bugs in the same repository, \condP cuts \modelSonnet's
time by 54\% and also lowers its cost.

\begin{table}[!t]
\centering\small
\begin{tabular}{l ccc c c}
\toprule
\swheadrow System & \code{black} & \code{sqlglot} & \code{pydantic} & Across repositories & Trap \\
\midrule
\modelOpus & 41.2 & 81.4 & 87.7 & 42.1 & 66.9 \\
\modelLuna & 46.7 & 53.7 & 10.4 & 58.4 & 58.1 \\
\modelSol & 49.3 & 18.3 & 58.8 & 34.3 & 96.5 \\
\modelFlash & 32.5 & 41.8 & 71.0 & 28.3 & 48.6 \\
\modelAstra & 39.1 & 7.0 & 46.5 & 33.9 & 91.5 \\
\modelHaiku & 17.0 & 41.6 & 38.2 & 24.4 & 92.9 \\
\modelSonnet & 27.8 & 36.7 & 25.3 & 28.7 & 84.1 \\
\modelTerra & 8.4 & 0.0 & 14.7 & 46.6 & 91.2 \\
\bottomrule
\end{tabular}
\caption{Mean scores for the three bundles per project, the five
multi-repository bundles and the one-command trap in
\code{sqlglot}.}
\label{tab:projectscore}
\end{table}

\begin{table}[!t]
\centering\small
\renewcommand{\arraystretch}{1.14}
\setlength{\tabcolsep}{10pt}
\begin{tabular}{lr rrrr rrrr}
\toprule
 & & \multicolumn{4}{c}{\modelOpus} & \multicolumn{4}{c}{\modelSol} \\
\cmidrule(lr){3-6}\cmidrule(lr){7-10}
 & & \multicolumn{2}{c}{\condP} & \multicolumn{2}{c}{\condB}
   & \multicolumn{2}{c}{\condP} & \multicolumn{2}{c}{\condB} \\
\cmidrule(lr){3-4}\cmidrule(lr){5-6}\cmidrule(lr){7-8}\cmidrule(lr){9-10}
\swheadrow Project & Bugs & Time & Cost & Time & Cost & Time & Cost & Time & Cost \\
\midrule
\code{black} & 5 & 1.05 & \textbf{1.29} & 1.21 & 1.17 & 0.91 & \textbf{1.32} & 1.04 & \textbf{1.93} \\
  & 10 & \textbf{0.39} & 0.99 & 0.86 & 1.02 & 0.78 & \textbf{1.46} & \textbf{0.78} & \textbf{1.71} \\
  & 20 & 0.67 & 0.94 & 0.87 & 1.05 & 0.50 & 0.91 & 0.65 & 1.67 \\
\addlinespace
\code{sqlglot} & 5 & 0.91 & \textbf{1.57} & 0.99 & 0.92 & 0.73 & 0.76 & 1.07 & 1.65 \\
  & 10 & 1.05 & \textbf{1.29} & 1.16 & 0.91 & 0.60 & 0.93 & 0.78 & \textbf{1.72} \\
  & 20 & \textbf{0.54} & 0.87 & \textbf{0.57} & 1.02 & \textbf{0.65} & 1.10 & 0.82 & \textbf{2.21} \\
\addlinespace
\code{pydantic} & 5 & 0.96 & \textbf{1.88} & 1.05 & 1.01 & 0.99 & \textbf{1.57} & 1.05 & 1.65 \\
  & 10 & 0.89 & \textbf{1.50} & 0.90 & 1.03 & 0.79 & 1.38 & 0.93 & \textbf{2.52} \\
  & 20 & 1.06 & 1.06 & 1.19 & \textbf{0.93} & 0.90 & 1.25 & 0.79 & \textbf{1.85} \\
\bottomrule
\end{tabular}
\caption{Both systems completed every run on the nine single-repository
bundles. Ratios of geometric means below 1 indicate savings in record
time or model cost relative to \condA. Bold marks ratios whose
95\% interval excludes 1.}
\label{tab:repos}
\end{table}

\paragraph{The one-command trap.}
\modelTerra delegates in all five runs on the trap, yet scores
91.2 (Table~\ref{tab:projectscore}). The score assigns no penalty
for starting a worker. On this task \condB has the shortest mean
record time (260 seconds) and costs about as much as \condA
(Table~\ref{tab:examples}).

\paragraph{When workers start and how much they cost.}
On the five multi-repository bundles, \modelSol and \modelAstra
each start workers before seeing test output in all 25 \condB
runs. On the nine single-repository bundles, they delegate in
89 of 90 runs between them, always after seeing test output.
The Claude models wait for a test summary in all 52 runs with
workers, while \modelTerra starts a worker within seven seconds
in all 75 runs, before any test output.

On the bundle with ten bugs each in \code{black} and \code{pydantic},
\modelOpus delegates in five of five runs and \modelHaiku in three.
Across all five \condB runs per system, workers account for 72\%
of \modelOpus's model cost and 2\% of \modelHaiku's.

\begin{table}[!t]
\centering\small
\setlength{\tabcolsep}{7pt}
\begin{tabular}{ll cc ccc}
\toprule
\swheadrow Project & System & \condB starts & \condC starts & Record time & Elapsed time & Cost \\
\midrule
\code{black}    & \modelOpus  & 0/5 & 3/3 & \textbf{0.69} & \textbf{0.78} & 1.00 \\
\code{sqlglot}  & \modelOpus  & 0/5 & 3/3 & 0.87 & 1.56 & 1.45 \\
\code{pydantic} & \modelOpus  & 0/5 & 3/3 & \textbf{0.75} & 1.03 & \textbf{1.67} \\
\addlinespace
\code{sqlglot}  & \modelHaiku & 0/5 & 3/3 & 0.57 & \textbf{0.70} & \textbf{0.15} \\
\code{pydantic} & \modelHaiku & 0/5 & 3/3 & 0.66 & 0.82 & 0.76 \\
\addlinespace
\code{sqlglot}  & \modelSol   & 5/5 & 3/3 & 1.10 & 1.06 & 1.04 \\
\code{pydantic} & \modelSol   & 5/5 & 3/3 & 1.14 & 1.15 & 1.11 \\
\bottomrule
\end{tabular}
\caption{All runs passed the designated tests on each ten-bug task.
The \emph{Starts} columns show how often the agent launched a worker.
Ratios compare geometric means (\condC/\condB) and appear in bold if
the 95\% interval excludes 1. Record time assumes fixed speeds, while
elapsed time measures the actual wait.}
\label{tab:askedrepos}
\end{table}

\Needspace{7\baselineskip}
\paragraph{Asking for subagents.}
For \modelOpus on ten \code{sqlglot} bugs, the \condC to
\condB ratio was 0.87 for record time but 1.56 for elapsed time
under controlled load (95\% interval 0.91--2.68,
Table~\ref{tab:askedrepos}). In one of three
\condC runs, the parent spent ten minutes in a shell loop before
starting its first worker. In another, seven test commands ran at once
on four cores. Record time treats the loop as one shell call and
assumes an idle machine for each test command.

\begin{table}[!t]
\renewcommand{\arraystretch}{1.16}
\centering\small
\setlength{\tabcolsep}{4pt}
\begin{tabular}{l cc r cc r}
\toprule
 & \multicolumn{3}{c}{\code{sqlglot}} & \multicolumn{3}{c}{\code{pydantic}} \\
\cmidrule(lr){2-4}\cmidrule(lr){5-7}
\swheadrow System & \condB starts & \condC starts & Cost ratio & \condB starts & \condC starts & Cost ratio \\
\midrule
\modelOpus & 0/5 & 0/3 & 1.3 & 0/5 & 0/3 & 1.3 \\
\modelSonnet & 0/5 & 0/3 & 1.1 & 0/5 & 0/3 & 1.0 \\
\modelHaiku & 0/5 & 0/3 & 2.0 & 0/5 & 0/3 & 0.9 \\
\addlinespace
\modelSol & 0/5 & 3/3 & 2.0 & 0/5 & 3/3 & 2.3 \\
\modelTerra & 5/5 & 3/3 & 1.6 & 5/5 & 3/3 & 1.7 \\
\modelAstra & 0/3 & 3/3 & 2.0 & 0/3 & 3/3 & 2.9 \\
\modelLuna & 0/3 & 3/3 & 1.5 & 0/3 & 3/3 & 2.0 \\
\bottomrule
\end{tabular}
\caption{A single bug broke six tests across four \code{sqlglot}
files and another broke nine across two \code{pydantic} files.
All runs passed the designated tests on both tasks. The \emph{Starts}
columns show how often the agent launched a worker, and cost
ratios compare arithmetic means (\condC/\condB).}
\label{tab:singleroot}
\end{table}

\begin{table}[t]
\centering
\small
\begin{tabular}{ll c cc cc}
\toprule
 & & Delegated & \multicolumn{2}{c}{Bugs diagnosed} & \multicolumn{2}{c}{\condB / \condA} \\
\cmidrule(lr){4-5}\cmidrule(lr){6-7}
\swheadrow System & Bugs & (\condB) & \condB & \condA & Elapsed time & Cost \\
\midrule
\modelOpus  & 10 & 0/6 & 0.82 & 0.80 & 1.05 & 1.02 \\
      & 20 & 4/5 & 0.84 & 0.87 & 0.76 & 0.82 \\
      & 40 & 3/3 & 0.83 & 0.84 & 0.52 & 0.90 \\
\addlinespace
\modelHaiku & 10 & 0/6 & 0.50 & 0.50 & 1.13 & 1.15 \\
      & 20 & 2/5 & 0.51 & 0.50 & 0.73 & 0.50 \\
      & 40 & 5/5 & 0.58 & 0.33 & 1.15 & 2.41 \\
\addlinespace
\modelLuna  & 10 & 4/5 & 0.20 & 0.10 & \multicolumn{2}{c}{---} \\
      & 20 & 5/5 & 0.28 & 0.10 & \multicolumn{2}{c}{---} \\
      & 40 & 5/5 & 0.23 & 0.20 & \multicolumn{2}{c}{---} \\
\bottomrule
\end{tabular}
\caption{Delegation counts and mean fractions of bugs diagnosed.
Each system shown has three \condA runs per task. We omit time
and cost ratios when the mean \condA diagnosis rate is below
31\%, as on all three tasks for \modelLuna. For \modelHaiku on
40 bugs, both ratio intervals include 1. We obtained no results
for \modelSol because the provider's safety filter blocked all
twelve attempts at crash triage.}
\label{tab:crash}
\end{table}

\Needspace{6\baselineskip}
\section{Crash triage}
\label{app:crash}

The 10-, 20- and 40-bug tasks contain 14, 26 and 50 crashes,
respectively (Table~\ref{tab:crash}). For each crash we compare
the function named for its group with the accepted functions for
the underlying bug, counting missing or duplicate entries as errors.
A bug counts as diagnosed if more than half its crashes match,
even when the agent places them in separate groups.

\Needspace{14\baselineskip}
\section{Reasoning effort}
\label{app:effort}

\begin{figure}[!t]
\centering
\begin{tikzpicture}
\begin{groupplot}[
  group style={group size=2 by 1, horizontal sep=1.6cm},
  width=0.47\linewidth, height=4.8cm,
  xmin=0.6, xmax=5.4,
  ymin=0.5, ymax=4.8, ytick={1,2,3,4},
  ymajorgrids, grid style={swInk!13},
  axis x line*=bottom, axis y line*=left,
  tick label style={font=\footnotesize}, label style={font=\footnotesize},
  title style={font=\footnotesize},
  xticklabel style={align=center},
  ylabel={Ratio to default \condB},
  legend style={draw=none,fill=none,font=\footnotesize,at={(0.03,0.97)},anchor=north west},
  legend cell align=left]
\nextgroupplot[title={\modelOpus (default medium)},
  xtick={1,2,3,4,5},
  xticklabels={{low\\3/18},{medium\\4/35},{high\\1/18},{xhigh\\3/18},{max\\2/18}}]
\addplot[mark=*,mark size=2pt,swForest,line width=0.9pt] coordinates {(1,0.81) (2,1.00) (3,1.18) (4,1.78) (5,4.47)};
\addlegendentry{Cost}
\addplot[mark=square*,mark size=1.8pt,swInk,line width=0.9pt,dashed] coordinates {(1,1.32) (2,1.00) (3,1.13) (4,1.32) (5,2.13)};
\addlegendentry{Record time}
\nextgroupplot[title={\modelSol (default low)}, ylabel={},
  xtick={1,2,3,4,5},
  xticklabels={{low\\30/35},{medium\\18/21},{high\\18/21},{xhigh\\19/21},{max\\19/21}}]
\addplot[mark=*,mark size=2pt,swForest,line width=0.9pt] coordinates {(1,1.00) (2,1.49) (3,1.50) (4,1.65) (5,1.93)};
\addplot[mark=square*,mark size=1.8pt,swInk,line width=0.9pt,dashed] coordinates {(1,1.00) (2,1.25) (3,1.35) (4,1.39) (5,2.05)};
\end{groupplot}
\end{tikzpicture}
\caption{Mean \condB cost and record time relative to each
system's default effort. We compute ratios per task and average
them across six tasks for \modelOpus and seven for \modelSol.
Fractions show runs with a worker out of all attempts at each
level.}
\label{fig:effort}
\end{figure}
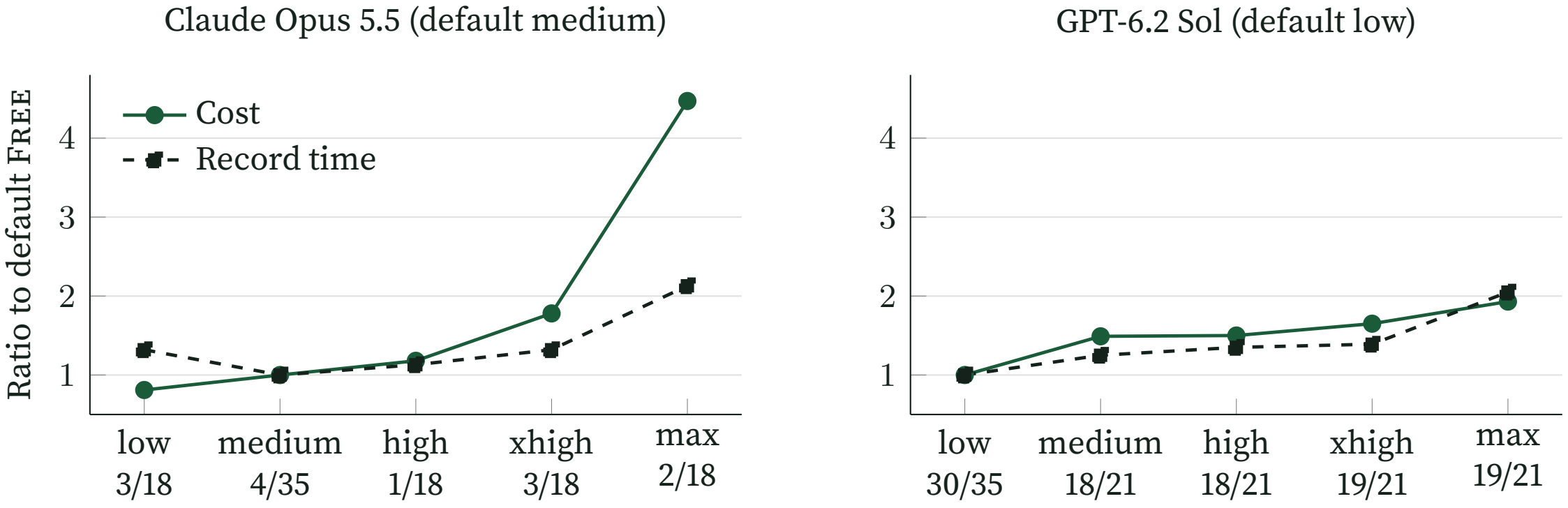

Figure~\ref{fig:effort} compares \condB time and cost at each effort
level with the system's default. We average per-task ratios over the
one-command trap and five single-repository bundles for \modelOpus
or six for \modelSol. Only the twenty-bug \code{sqlglot} bundle
prompts \modelOpus to delegate, while \modelSol delegates on all six
bundles at every level and on the trap at the two highest levels.
Both systems complete every repair. Without \condA and \condP runs
at nondefault levels, this experiment cannot measure a change in
the SoS score.

We run each task
in \condB three times per nondefault level and five times at
the default, with workers inheriting the parent's effort level.
On ten \code{black} bugs, \modelOpus has ten default runs, five
of which enter the main score. Its effort comparison excludes
the twenty-bug \code{black} bundle because some runs read the
installed fixes.

\end{document}